\documentclass[11pt,a4paper]{article}

\usepackage[T1]{fontenc}
\usepackage[utf8]{inputenc}
\usepackage{lmodern}
\usepackage[margin=2.5cm]{geometry}
\usepackage{amsmath,amssymb,amsthm}
\usepackage{booktabs}
\usepackage{enumitem}
\usepackage{microtype}
\usepackage{hyperref}
\hypersetup{colorlinks=true,linkcolor=black,citecolor=black,urlcolor=blue}

\newtheorem{proposition}{Proposition}
\newtheorem{definition}{Definition}

\title{BV-SALA Savings Layer:\\ Verifiable Measurement of Cost Savings in Large Language Model Applications\\ \large (Open-Core Edition)}
\author{Joan-Marc Fisa\\ \small Founder, BiVelio Inc\\ \small \texttt{jmfisa@bivelio.com} \quad \url{https://savings.bivelio.com}}
\date{15 November 2026 (v2.3-r1; open-core release 1.2.0) \\ \small Preprint --- technical report\\ \small DOI: 10.5281/zenodo.24278852}

\begin{document}
\maketitle

\begin{abstract}
Cost claims for large language model (LLM) applications require an explicit workload, cost
basis and counterfactual. BV-SALA is an open-core SDK and gateway integrating established
optimization mechanisms with usage accounting. We specify provider usage as disjoint billable
categories, distinguish observed costs from reference-valued and estimated counterfactuals,
and separate mechanism diagnostics from experimental attribution. Recomputing public
September 2026 artifacts yields a pooled list-price cost reduction of \textbf{31.50\,\%}
(percentile family bootstrap interval 25.74--36.75\,\%) on \texttt{gpt-4o-mini}, and
\textbf{75.08\,\%} (69.31--79.60\,\%) on \texttt{claude-sonnet-5}. The corresponding
equal-family means are 22.88\,\% and 70.71\,\%; these answer different questions.
Approximately \textbf{41.08 percentage points} of the Anthropic pooled result correspond to a
descriptive net cache-pricing contrast, not an independently identified causal effect.
Additional public November summaries report cost reductions from prefix reordering, response
reuse and a model cascade; these are exploratory and do not establish quality
non-inferiority. We identify explicit limits of line-based prefix reordering, replay
equivalence and permissive answer matching. The contribution is a measurement and
reproducibility framework, with results bounded to the published workloads and prices. No
invoice reconciliation, general semantic-preservation guarantee or independent live replication
is claimed.
\end{abstract}


\clearpage

\section{Introduction}\label{sec:intro}

LLM applications incur provider usage charges as well as infrastructure, orchestration and
verification costs. Caching, compression and model routing may reduce some of these costs, but
a percentage alone does not identify what was measured, which baseline was used, or whether
answer quality was preserved. A list-price usage reduction is also distinct from a reduction in
a reconciled invoice.

BV-SALA combines established interventions in an SDK and local gateway. The contribution
evaluated here is their integration with an auditable measurement contract, rather than the
invention of response caching, prefix caching or routing. Four diagnostic ledgers record avoided
calls, eliminated tokens, compressed tokens and provider-cached tokens. Their counts have
different meanings and are not independently additive causal effects.

This revision makes three distinctions explicit: (i) cost aggregation versus equal-family
performance; (ii) accounting arithmetic versus causal attribution; and (iii) successful software
checks versus task-quality guarantees. It corrects the original estimator description to match the
public analysis code. Historical SDK 0.4.31 experiments remain evidence about that version and
workload, not a live revalidation of every feature of release 1.2.0.

The research questions are: what cost contrast is supported by the public artifacts; what
uncertainty the recorded sampling design permits; which mechanism effects can be separately
identified; and which operational and quality claims require further evidence. The November
experiments are treated as exploratory. The term \emph{preregistered} is reserved for a protocol
with a verifiable record preceding the relevant data collection.

\section{Related work}\label{sec:related}

Token pricing is a commercial decision, not a property of the Transformer. One line of work
reuses computation: PromptCache~\cite{promptcache}, CachedAttention~\cite{cachedatt},
SGLang~\cite{sglang} and CacheBlend~\cite{cacheblend} study attention or KV-cache reuse, and
Anthropic and OpenAI document provider-side prompt caching~\cite{anthropic-pc,openai-pc}.
These mechanisms can lower usage charges, but an experiment must distinguish caching already
present in both arms from caching \emph{enabled} by the intervention---the attribution problem
of Section~\ref{sec:anthro}.

A second line reduces prompt tokens: LLMLingua~\cite{llmlingua}, LLMLingua-2~\cite{llmlingua2}
and gist tokens~\cite{gist}. A third reuses responses: GPTCache~\cite{gptcache},
SCALM~\cite{scalm}, MeanCache~\cite{meancache} and vCache~\cite{vcache} address freshness,
privacy and per-prompt error bounds; P-CHR AUC and Operational Retention Rate evaluate
deployment~\cite{opgap}. Routing systems such as FrugalGPT~\cite{frugalgpt},
RouteLLM~\cite{routellm} and RouteNLP~\cite{routenlp} select among models and calibrate
escalation. Serving-efficiency work---vLLM~\cite{vllm}, SGLang~\cite{sglang}, speculative
decoding~\cite{specdec}---is orthogonal, as this paper does not measure throughput.
OpenTelemetry's GenAI conventions~\cite{otel} provide a vocabulary, not cost attribution.

BV-SALA combines established mechanisms with request-identity guards, separate ledgers,
abstention controls and economic gating; its differentiation is the integration of accounting and
safety, not any single mechanism. vCache is the closest comparator for semantic caching; this
work does not establish equivalent guarantees or hit rates. Structured-data rewriting requires
task- and model-specific quality evaluation: Notation Matters shows token reductions can reduce
tool-calling accuracy~\cite{notation}. The uncertainty discussion uses established
terminology~\cite{jcgm100,jcgm200} without asserting calibration-chain traceability.

\section{System model and accounting object}\label{sec:model}

\subsection{Notation and cost basis}
We distinguish a \textbf{logical request} from a \textbf{provider execution}. A logical request may
cause no execution when a response is replayed, one execution, or several executions when
routing, escalation, or retries are involved. All reported monetary amounts are valued at a
specified version of the list-price catalog. They are not negotiated or reconciled invoices.

For execution $e$, let the normalized usage vector be
\begin{equation}
x_e \;=\; \bigl(n_{u,e},\, n_{r,e},\, n_{w5,e},\, n_{w1,e},\, n_{o,e}\bigr),
\end{equation}
where the components are uncached input, cache-read input, five-minute cache-write input,
one-hour cache-write input, and billable output tokens. These are \textbf{non-overlapping
billing categories}; write categories not offered by a provider are omitted. Let $\pi_{e,k}$ be
the list price in USD per million tokens for category $k$, the model and endpoint used by
execution $e$, the applicable billing mode, and the stated catalog version. Define
\begin{equation}
C_e \;=\; 10^{-6}\!\sum_{k\,\in\,\{u,r,w5,w1,o\}} \pi_{e,k}\, x_{k,e} \;+\; g_e,
\label{eq:coste}
\end{equation}
where $g_e$ contains any separately itemized charges included in the stated scope. The
experiments below concern provider token charges; ancillary charges and local infrastructure
costs that were not measured are outside that scope, not evidence of zero cost. Additional
billable categories require an explicit extension of the usage vector and catalog. Batch and
cache prices must be represented by the applicable rates, rather than by adding purported
discount percentages.

The mapping from raw counters to $x_e$ is provider-specific. If a raw input counter includes
cache reads or writes, those components are subtracted before assigning $n_{u,e}$; if it
excludes them, they are not subtracted again. Reasoning tokens are included exactly once in
billable output according to the provider's counter semantics. A separately reported reasoning
count is not an additional charge when already included in the output total. A missing counter
or price is not silently replaced with zero. Partial observations must retain their
incompleteness.

For an arm with execution set $E$, its cost is $C_{\mathrm{arm}}=\sum_{e\in E} C_e$. This sum
includes every billable attempt, including cheap-model attempts before escalation, repeated
attempts, and failed attempts when they incur a charge. Known executed costs and missing or
reconstructed components must be reported separately. An avoided execution has zero actual
provider-execution cost, but its counterfactual cost requires separate evidence. The catalog
implementation stores token prices per 1{,}000 tokens; this is equivalent to
Equation~(\ref{eq:coste}) only with the corresponding unit conversion.

\subsection{The layer and its report}

\begin{definition}[Stateful request policy]
The layer is a stateful policy. Given a logical request $r$ and current state $s$, it may return
a stored response or initiate one or more provider executions, possibly adapting later decisions
to earlier responses. Its output consists of the response, a report $R$, and updated state
$s'$. State includes relevant cache contents, freshness metadata, configuration, and execution
history. Provider responses and cache behavior may be stochastic or depend on state outside the
layer's control.
\end{definition}

This model does \textbf{not} assume that identical request bodies imply identical provider
responses or usage counters. Cold and warm prefix caches alone can change usage categories for
otherwise identical requests. Exact request matching establishes a key match under the
implemented identity policy; it does not, by itself, establish that a cached answer remains
correct, authorized, or fresh. Likewise, a reversible serialization, a declared delimiter, or a
valid output schema is not a proof of task-level semantic equivalence. Each mechanism needs
explicit applicability conditions and a stated quality-evaluation scope. Unsupported transforms
should decline without changing the request.

\begin{definition}[Report]
A report $R$ records logical requests, provider executions, normalized usage, activity ledgers,
costs, provenance, and traces. The four activity ledgers are avoided calls, eliminated tokens,
compressed tokens, and provider-cached tokens. They describe different activities and units.
They are not assumed to be four additive monetary or causal contributions. Cost reporting
distinguishes baseline, actual, ratio, catalog version, and evidence basis.
\end{definition}

\begin{definition}[Evidence provenance]
For each reported quantity, \texttt{measured} denotes an observed counter, or a cost obtained
from observed usage and specified catalog prices; \texttt{reference} denotes a value borrowed
from an explicitly identified prior execution under a stated matching rule; \texttt{estimated}
denotes a reconstructed value; and \texttt{unmeasured} denotes a required observation that is
absent.
\end{definition}

These labels are a reporting convention, not probabilities of correctness. Baseline cost, actual
cost, and any attributed effect retain separate provenance. A derived quantity cannot be assigned
stronger provenance than the weakest necessary input without additional evidence. Mixed observed
and reconstructed components must be disclosed. Missing values must not be presented as complete
totals. In particular, \texttt{measured} usage valued at list prices does not imply invoice
reconciliation, semantic correctness, or causal attribution.

\subsection{Accounting and factorial attribution}\label{sec:atribucion}
For positive baseline cost, the observed aggregate reduction is
\begin{equation}
R \;=\; 1 - \frac{C_{\mathrm{opt}}}{C_{\mathrm{base}}} .
\label{eq:reduccion}
\end{equation}
If $C_{\mathrm{base}}=0$, this ratio is undefined and is reported as unavailable. Negative
reductions are permitted: an intervention can increase cost. This identity depends on complete,
consistently scoped arm costs, not on a partition of savings among activity ledgers.

For attribution, consider a specified two-factor experiment. Let $C_{ab}$ denote the cost for the
same workload and price basis with factor states $a,b\in\{0,1\}$. The factors may, for example,
be response deduplication and explicit prefix-cache markers. Observed finite-run cell costs and
population expected cell costs must not be interchanged without specifying which is intended.

\begin{proposition}[Two-factor cost identity]
Define the cost interaction
\begin{equation}
IC \;=\; C_{11} - C_{10} - C_{01} + C_{00}.
\end{equation}
Then the combined cost reduction satisfies
\begin{equation}
C_{00} - C_{11} \;=\; (C_{00} - C_{10}) + (C_{00} - C_{01}) - IC .
\end{equation}
If $C_{00}>0$, the corresponding reduction ratios satisfy
$R_{11}=R_{10}+R_{01}-IC/C_{00}$, where $R_{ab}=(C_{00}-C_{ab})/C_{00}$.
\end{proposition}

\begin{proof}
Substitution of the definition of $IC$ cancels $C_{10}$ and $C_{01}$ and leaves
$C_{00}-C_{11}$. Division by a positive $C_{00}$ gives the ratio identity.
\end{proof}

This is an exact algebraic contrast, not a claim of algorithmic novelty or a guarantee of causal
identification. Positive $IC$ means that the combined saving is smaller than the sum of the two
baseline-relative standalone savings. Its sign is therefore opposite to the residual in a
sum-of-savings equation. Estimating a causal interaction requires an appropriate assignment and
state-control protocol; uncertainty requires independent replicated units or other justified
inference. Traces showing that two mechanisms ran do not observe their absent-intervention
counterfactuals. Neither those traces nor the largest interaction observed in a finite sample
establish a bound for future workloads. Routing, output-length changes, retries, and other effects
also need explicit contrasts if attributed.

\subsection{The open-core contract}
In the described distribution, community mode grants local feature entitlements without a
license key or a control-plane dependency. Availability of a feature is distinct from whether it
is enabled by its default configuration: opt-in mechanisms remain opt-in. With no cloud key, the
local layer sends no BiVelio telemetry; provider API traffic needed to serve requests is separate.
A supplied invalid, expired, or revoked key fails the license gate. With a valid cloud key, the
additional telemetry surface is the per-request metadata specified by the Cloud Services Terms,
excluding prompt content, completions, and provider credentials. Community mode has no cloud
revocation channel by design (Section~\ref{sec:limits}). These are distribution and configuration
properties, not experimentally measured cost reductions.

\subsection{Metering the three protocols}
The gateway observes usage from Anthropic Messages, OpenAI Chat Completions/Responses, and the
Gemini protocol. For Gemini, \texttt{:generateContent} and \texttt{:streamGenerateContent},
including their supported streaming transports, are forwarded while the observer maps
\texttt{usageMetadata}. The mapping separates cache reads from uncached input and accounts for
billable thinking output according to the native protocol's counter semantics. Other protocol
adapters require their own mapping; similarly named fields must not be assumed to have identical
inclusion rules. A stream without the required final usage remains \texttt{unmeasured}, or
partially measured where specific counters are available. Protocol-fidelity tests validate the
tested formats and forwarding behavior; they do not establish savings or invoice accuracy.

\subsection{The cache-break audit}\label{sec:audit}
The deterministic, local audit scans the cacheable \texttt{system} header for ISO 8601 and RFC
2822 timestamps, UUID v4 values, and epoch timestamps, and records a \texttt{cache-audit} trace
and a warning keyed by the detected pattern. Such content can indicate a variable prefix that
reduces cache reuse. A pattern match does not prove that the value changes between requests or
that moving it preserves meaning. A changed prefix can invalidate reuse from the affected
position onward; the actual outcome depends on the provider's cache rules and eligible stable
prefix. The audit itself is diagnostic and does not rewrite the prompt. No general claim that
this is the dominant production failure mode is made without workload data.

\subsection{Levers inside the batch}
The batch surface shares elision by supersession and optional tool-output compaction with the
generation pipeline. This parity claim is limited to the transformations and options common to
both paths; it does not cover every generation-only lever. Byte-level parity tests can establish
that the two paths produce the same transformed payload for tested inputs and options. They do
not establish task-level losslessness of either path.

Opt-in intra-batch deduplication submits one execution for matching final provider bodies and
replays its result to the matching logical requests. Its applicability requires that the
workload's contract permits response replay under the relevant identity, authorization, sampling,
and freshness conditions. It is not equivalent to obtaining independent fresh samples, and
identical bodies do not guarantee identical fresh provider responses. The deterministic adapter
benchmark validates execution counting under its fixture. Counts, input tokens, and monetary
savings are reported separately; equal percentage reductions require additional workload and
pricing conditions. Each submitted execution is counted once in actual cost.

\subsection{The cacheable-prefix reorder}\label{sec:reorden}
With explicit opt-in through \texttt{savings.cachePrefix}, the described transform moves
matching lines from a leading string \texttt{system} message to the end of the header, splits
the stable and moved portions, and marks only the stable portion as the cacheable prefix. It
declines when there is no movable content or no stable content. The reviewed trace records the
number of moved lines and detected patterns, not the moved text or exact offsets.

The resulting stable prefix can enable provider-cache reuse when length, TTL, placement, request
compatibility, and provider state permit it. Byte stability is a mechanical precondition, not a
guarantee of a hit. Keeping the same lines in a different order does not guarantee equivalent
model behavior, so task-level quality requires evaluation. The provider supplies the cache
tariff; the intervention may enable its use. Those two facts must be kept distinct when
interpreting savings.

\section{Measurement methodology}\label{sec:metodo}

\subsection{Design}
The live SDK comparisons execute baseline and instrumented arms on paired constructed content.
Families group related requests; the gateway analysis instead uses sessions and a reconstructed
counterfactual. The two designs have different evidence bases. Both arms of a live comparison use
a common price-catalog version, while execution-specific model and cache rates are retained.
Repeated calls are affected by state. A reproducible protocol must specify arm order, cache
initialization and warming, TTL, isolation or sharing of cache keys, model identifiers, sampling
parameters, scheduling, and failed-attempt handling. Pairing alone does not remove temporal
confounding or cache spillover. Where such controls are not established, the comparison is an
observed paired contrast on the executed workload rather than an isolated causal effect of one
mechanism.

\subsection{Estimator}
Let $b_f$ and $o_f$ be total baseline and optimized costs for family $f$, including all executions
in the respective arm. The primary economic estimator implemented by the paired benchmark is the
pooled ratio of cost sums,
\begin{equation}
\widehat{R}_{\mathrm{pooled}} \;=\; 1 - \frac{\sum_{f=1}^{F} o_f}{\sum_{f=1}^{F} b_f},
\qquad \textstyle\sum_f b_f > 0 .
\label{eq:pooled}
\end{equation}
It measures reduction in the aggregate cost of that workload. When every $b_f>0$, it is a
baseline-cost-weighted average of family reductions,
\begin{equation}
\widehat{R}_{\mathrm{pooled}} \;=\; \sum_f w_f\,R_f, \qquad
w_f \;=\; \frac{b_f}{\sum_j b_j}, \qquad R_f \;=\; 1 - \frac{o_f}{b_f}.
\end{equation}
A distinct secondary descriptive statistic is
$\widehat{R}_{\mathrm{macro}}=F^{-1}\sum_f R_f$, which gives each family equal weight. The two
statistics answer different questions and need not agree. The macro statistic is undefined for a
family with zero baseline cost unless an explicit exclusion policy is stated; it is not
substituted for the pooled estimator. Neither statistic automatically predicts the reduction for
a future workload with a different mix of requests. Financial break-even arithmetic additionally
assumes that the reduction applies to the priced bill and that all relevant incremental charges
are included.

\subsection{Uncertainty}
The percentile cluster bootstrap samples $F$ family indices with replacement for each of
$B=10{,}000$ resamples, retains the complete paired records of each sampled family, and
recomputes Equation~(\ref{eq:pooled}) from the resampled cost sums. The interval consists of the
empirical 2.5th and 97.5th percentiles. The historical gateway report describes session-level
resampling; its interval is not independently recomputed here because the required session-level
costs were not located in the public artifacts. A zero-denominator resample is undefined and must
be disclosed rather than assigned an artificial ratio. The seed, quantile convention, resample
count, and input-artifact identifier are required for exact numerical reproduction.

Resampling families preserves observed within-family dependence. Its inferential interpretation
requires a population of exchangeable independent family units, or another explicit justification
for the resampling model. Shared provider-cache state, execution days, accounts, or scheduling
can induce dependence between families that this procedure does not capture. The interval does
not incorporate uncertainty from unmeasured costs, reconstructed counterfactuals, price errors, or
uncontrolled state. It is a percentile interval, not BCa~\cite{efron,davison}, and does not correct
an unsupported design or a mismatch of estimands. No universal $O(1/F)$ bias claim is made for
the mean of family ratios.

\subsection{Interpreting the Anthropic comparison}\label{sec:anthro}
The instrumented arm enables explicit \texttt{cache\_control} markers and reports more cache-read
usage. This supports a descriptive account of how its observed usage differs from the baseline.
Comparing cache-read counts alone does not isolate a causal saving: writes, uncached input,
output length, avoided executions, and cache state may also change. The previously reported
approximately 41-percentage-point attribution must therefore be treated as a descriptive
calculation under its specified counterfactual assumptions, not as a separately identified causal
effect. A defensible numerical attribution requires its formula, price basis, and contributing
usage records. A factorial comparison on another model or workload does not retrospectively
identify this effect.

\subsection{What the method cannot do}
These comparisons do not establish invoice reconciliation, generalization beyond the stated
workload and resampling model, or quality and latency non-inferiority. Observed agreement on a
small answer-key test is a useful exploratory result, but non-inferiority additionally requires a
prespecified endpoint, margin, sampling design, and appropriate one-sided interval or test.
Activity counters, cost contrasts, semantic quality, and operational correctness are separate
claims with separate evidence requirements (Section~\ref{sec:threats}).

\section{Experimental design}\label{sec:diseno}
The primary artifacts are dated 28 September 2026 and identify SDK 0.4.31. The OpenAI workload
contains 200 logical requests in 100 families: 100 original GSM8K-derived questions, 60 exact
repetitions, 10 surface paraphrases, 10 lexical paraphrases, 10 numeric variants and 10 word
variants. The latter two categories change the expected answer; they are not answer-preserving
paraphrases. Thus the realized mix is 50\,\% original, 30\,\% exact-repeat, 10\,\% paraphrase
and 10\,\% answer-changing variation across the workload, not within every family. Family sizes
vary from one to six requests.

The Anthropic artifact contains 62 requests in 31 families: 31 originals, 19 exact repetitions,
and three examples of each of the other four categories. Family sizes vary from one to five. For
both models, logical requests must be distinguished from provider executions: a served cache hit
remains a logical request but does not execute a new provider call. The paired families are the
units resampled in the published bootstrap.

The data permit computational reproduction of the reported aggregate analysis. They do not
authenticate the provider origin of every stored counter, independently rerun the APIs, or
establish population representativeness. Shared provider-cache state may introduce dependence
across families; the reported bootstrap conditions on the observed run and does not reconstruct
cache warm-up under resampled request orders.

\section{Results}\label{sec:resultados}

\subsection{Recomputed historical SDK experiments}
Table~\ref{tab:hist} reports the ratio of aggregate costs used by the public code. Costs are USD
at the recorded list-price basis. Bootstrap intervals use 10{,}000 family resamples and seed
\texttt{0xa11}; they are percentile intervals, not BCa intervals.

\begin{table}[h]
\centering
\begin{tabular}{lrrl}
\toprule
Model & Baseline USD & Optimized USD & Reduction [95\,\% interval] \\
\midrule
\texttt{gpt-4o-mini} & 0.0412380 & 0.0282477 & \textbf{31.50\,\%} [25.74; 36.75] \\
\texttt{claude-sonnet-5} & 0.3152840 & 0.0785669 & \textbf{75.08\,\%} [69.31; 79.60] \\
\bottomrule
\end{tabular}
\caption{Offline recomputation of published September 2026 artifacts; no new provider calls.}
\label{tab:hist}
\end{table}

As a secondary estimand, the equal-family mean is 22.88\,\% [17.56; 28.10] for OpenAI and
70.71\,\% [65.69; 75.40] for Anthropic, using the same bootstrap draws. This difference is a
weighting effect, not an arithmetic contradiction. The original manuscript described this
secondary estimand while reporting the pooled result.

In the Anthropic artifact, the baseline has no cache reads or writes. The optimized arm records
72{,}447 read tokens and 1{,}767 written tokens across 42 provider executions for 62 logical
requests. The pricing contrast
\begin{equation}
D_{\mathrm{cache}} \;=\; \frac{(2.00-0.20)\cdot 72{,}447 \;-\; (2.50-2.00)\cdot 1{,}767}{10^{6}}
\;=\; 0.1295211\ \text{USD}
\end{equation}
is 41.08\,\% of the baseline cost. This values those observed tokens against ordinary input
pricing. It does not isolate a causal effect while holding response reuse, model outputs and
cache history fixed. In particular, absent calls cannot also read the provider cache.

\subsection{Counterfactual gateway replay}
The original report gives 2.49\,\% [1.50; 3.57] for 19{,}779 requests, 51 sessions and 13 days.
This is retained as an author-reported historical counterfactual estimate, not as a live paired
measurement. Reused measured counters and reconstructed components must retain separate
provenance; a mixed estimate cannot be upgraded wholesale to measured evidence. Raw gateway
logs remain private. Before using this as a primary independently reproducible result, publish
the exact session-level baseline/optimized totals, their inclusion rules and a runnable analysis
tied to this interval.

\subsection{Batch deduplication checks}
A counting adapter verifies that byte-identical bodies can be executed once and the resulting
response replayed to duplicates. For equal-weight synthetic requests, duplicate fractions of
10, 30 and 50\,\% produce the corresponding execution-count reductions. This is a deterministic
adapter check. It does not prove that two independent provider executions would return identical
answers, even at temperature zero. Monetary and token reductions equal the duplicate fraction
only under the relevant equal-cost or equal-token assumptions. Replay must be an explicit part
of the application's output contract.

\subsection{Prefix reordering: observed cost and structural limitation}
A mechanical 1{,}000-request check reports one stable prefix after reordering and 69.6\,\% of
system bytes in that span. Byte stability is an eligibility condition, not a provider hit-rate
measurement; eligibility also depends on length, expiration, scope and provider policy. A changed
prefix may still leave an earlier eligible prefix reusable.

The public 20-request-per-arm \texttt{claude-haiku-4-5} summary reports no reads and 126{,}260
written tokens without reordering. With reordering, it reports 119{,}567 read tokens, 6{,}293
written tokens and a 95\,\% request hit rate. Recorded costs are \$0.166225 and \$0.02865795, a
reduction of \textbf{82.76\,\%} in this constructed sequence. These totals include the write
premium. No quality non-inferiority or interval across independent runs is established.

The line-based transformation is \textbf{not structure-preserving in general}. For example,
moving an ISO-timestamp property line out of a multiline JSON system block can make valid JSON
invalid. An offline regression case demonstrates this failure without invoking a model. Therefore
the transformation must not be described as universally lossless. Explicit caller-supplied stable
and dynamic segments are a proposed replacement; they are not claimed to be implemented by the
reviewed release. Prompt-order sensitivity still requires task evaluation.

\subsection{Repeat-rate pilot: corrected denominator}
The generator uses 20 unique questions and appends $\lfloor 20q\rfloor$ repetitions.
Consequently $q$ is repeats per unique question; the realized fraction among all requests is
$\rho=\lfloor 20q\rfloor/(20+\lfloor 20q\rfloor)$.

\begin{table}[h]
\centering
\begin{tabular}{rrrrr}
\toprule
Generator $q$ & Requests & Actual repeat fraction & Avoided repeats & Reported saving \\
\midrule
0.3 & 26 & $6/26=23.08\,\%$ & 5/6 & 14.67\,\% \\
0.6 & 32 & $12/32=37.50\,\%$ & 10/12 & 23.67\,\% \\
\bottomrule
\end{tabular}
\caption{Exploratory \texttt{gpt-4o-mini} runs; savings taken from stored ratio fields.}
\label{tab:rho}
\end{table}

The stored dollar totals are rounded and cannot reproduce the ratio fields exactly. Publish
unrounded totals or integer accounting units in the next artifact. The summary does not explain
why every repeat was not served from cache; request-level admission and skip reasons are needed.
These two runs are not a general response curve or a calibrated quality evaluation.

\subsection{Exploratory factorial: response reuse and prefix caching}
The four cells contain the same 12 questions and 12 repeats on \texttt{claude-haiku-4-5}, with a
per-cell salt intended to isolate provider caches. Here ``dedup'' refers to the
exact-response-cache policy in the live harness, not the batch API operation.

\begin{table}[h]
\centering
\begin{tabular}{ccrr}
\toprule
Response reuse & Prefix caching & Cost USD & Avoided calls \\
\midrule
Off & Off & 0.178171 & 0 \\
Off & On & 0.031128 & 0 \\
On & Off & 0.119482 & 8 \\
On & On & 0.025044 & 7 \\
\bottomrule
\end{tabular}
\caption{Public aggregate cells from 15 November 2026. No replicated-cell uncertainty is
reported.}
\label{tab:factorial}
\end{table}

With $C_{00},C_{01},C_{10},C_{11}$ in table order, the cost interaction is
$IC=C_{11}-C_{10}-C_{01}+C_{00}=0.052605$ USD. The combined reduction is
$1-C_{11}/C_{00}=85.94\,\%$. The two baseline-relative savings cannot be added without
subtracting $IC$: avoided calls remove opportunities for cache reads. This is an algebraic
decomposition of recorded cell totals. The difference in admitted repeats (8 versus 7), fixed
execution sequence and lack of independent replicated cells prevent a precise causal attribution
claim with a sampling interval. The cached block recorded in this artifact is 7{,}229 provider
tokens; approximate token lengths in earlier prose should not substitute for that counter.

\subsection{Cascade cost pilot; quality result not validated}
On 24 trivia questions, the published summary compares \texttt{claude-opus-5-5} with a cascade
serving all 24 requests through \texttt{claude-haiku-4-5}, with no escalations. Costs of
\$0.064568 and \$0.020718 imply a \textbf{67.91\,\%} reduction. The artifact records 24/24
accepted answers in each arm and 23/24 agreement after text normalization, rather than verbatim
agreement.

The evaluation function accepts a response containing the expected answer as a substring. For
example, it accepts ``not Paris'' for ``paris'' and ``12'' for ``2''. This proves that the grader
is permissive; it does not prove that those errors occurred in the recorded responses. Because
individual responses are absent from the public summary, its 24/24 scores cannot be independently
regraded. These scores must not support a non-inferiority claim.

A future paired non-inferiority evaluation must specify a quality metric, margin $\delta$,
one-sided significance level, sampling population, sample-size justification and a validated
grader before collection. For accuracy difference $\Delta=p_B-p_A$, the criterion is a suitable
one-sided lower confidence bound exceeding $-\delta$. Even 24 independently sampled and
perfectly graded cases with zero additional failures give a one-sided 95\,\% upper bound
$1-0.05^{1/24}=11.73\,\%$ on the probability of an additional failure (baseline correct and
cascade incorrect). This illustration is not a retrospective non-inferiority test of the present
selected trivia set.

Following this review, a corrected exploratory re-run (15 November 2026) replaced the grader
with an exact normalized match against per-question declared acceptance sets and published the
individual answers of both arms. It records 24/24 accepted answers in each arm, 23/24 normalized
agreement, costs \$0.064568 and \$0.020718 ($-67.91\,\%$), and zero escalations (artifact:
\texttt{benchmarks/evidencia/cascada-piloto-corregido-2026-11-15.json}). This is a regradeable
exploratory pilot, not a non-inferiority test; the caveats above remain in force.

\section{Economic scope and deployment implications}\label{sec:economia}
Model price comparisons are conditional arithmetic. Cross-model savings require complete usage,
escalation costs and a validated quality gate; an output schema verifies form rather than truth.
Historical price rows should be frozen with effective date, model identifier, region, tier,
cache-write lifetime and currency assumptions, rather than reconstructed from a moving latest
catalog.

For a deployment with baseline list-price spend $B$, applicable pooled reduction $R$, incremental
operating cost $H$ and service fee $F$, net benefit is $RB-H-F$. A historical example
$F=15$ EUR and $R=0.315$ gives $B^{*}=47.62$ EUR only if $H=0$ and the workload and currency
basis are appropriate. It is not a current price offer or a forecast. Gross provider savings and
all-in deployment economics should be reported separately.

\section{Threats to validity}\label{sec:threats}
The experiments use small constructed workloads with deliberate repetition. Families may share
cache history, and the original family bootstrap does not remove dependence between families. A
stronger design randomizes policy order across independent workloads or time blocks, preserves
chronological execution within each block, and isolates or explicitly measures warm-up. Provider
model changes, output stochasticity, time-varying tariffs and cache policies limit
transportability.

Public artifacts support offline recomputation but are not signed provider receipts or reconciled
invoices. Some November artifacts contain only rounded aggregates and selected traces.
Counterfactual replay introduces additional modeling uncertainty not represented by resampling
observed records alone. Results from SDK 0.4.31 do not validate all behavior of SDK 1.2.0. No
independent live replication or population-level quality, freshness or latency guarantee has been
established.

\section{Limitations}\label{sec:limits}
The layer integrates known optimization mechanisms; this report does not establish exclusive
scientific priority or patentability. The diagnostic ledgers prevent particular reporting
confusions only if event identity and cost provenance are correct. They do not by themselves
identify causal savings. Community mode's absence of a revocation channel is a distribution
property, not an experimental result. Generic line rearrangement, compression and semantic cache
hits require application-specific validity checks. The reviewed subset of implementation is not a
comprehensive security or billing audit.

\section{Prospective research plan}\label{sec:plan}
\begin{enumerate}[leftmargin=1.6em]
  \item Freeze a protocol before the next collection: hypotheses, estimands, randomization unit,
  cache initialization, stopping rules, quality margin and analysis code.
  \item Replicate the response-reuse/prefix-cache factorial across independent blocks; publish
  all four cells, execution order, uncertainty and cache-state handling.
  \item Sweep the realized repeat fraction, recording token and cost weights, cache admission,
  skip reasons and final usage for every request.
  \item Replace permissive substring grading with task-specific validated grading and publish
  paired outputs or suitable auditable access. Separate gate selection data from retained
  evaluation data.
  \item Evaluate explicit stable/dynamic prompt segmentation, structured data, negations, tool
  calls, freshness and tenant boundaries.
  \item Reconcile one deployment with provider invoices and measure incremental infrastructure
  and verification costs.
  \item Archive immutable data/code/catalog versions and obtain an independent live replication.
\end{enumerate}
These items are a prospective plan. The presence of similar topics in an earlier roadmap is not
itself evidence of a fully specified preregistration.

\section{Data and code availability}\label{sec:datos}
Public repository: \url{https://github.com/BiVelio/bivelio-savings-layer}. Review snapshot:
\texttt{239c84b99fe8320f7efaa9da9e63def08d62aed6}.

Historical primary artifacts are \texttt{docs/benchmarks/2026-09-28/gsm8k-0431.json} and
\texttt{docs/benchmarks/2026-09-28/gsm8k-0431-claude.json}, with the corresponding CSVs. The
estimator is implemented in \texttt{benchmarks/stats.ts} and called by
\texttt{benchmarks/publicados/gsm8k/medir.ts}. November summaries are in
\texttt{benchmarks/evidencia/}; harnesses are in \texttt{benchmarks/experimentos/}. The public
benchmark index is \url{https://savings.bivelio.com/benchmarks}.

The companion review package contains an offline recomputation script, selected public fixtures,
hashes and targeted counterexamples. It supports recalculation of the claims explicitly
identified as recomputed. New API experiments require credentials and execution costs and were
not run for this revision. The draft needs author review and the identified quality-evidence work
before submission.

\section{Conflict of interest}\label{sec:coi}
The original author is the founder of BiVelio Inc, which develops the evaluated product. This
proposed editorial and technical revision does not constitute independent live replication or
peer-review acceptance.

\clearpage

\section*{Appendix A. Exact recomputation procedure}
For the two historical GSM8K artifacts:
\begin{enumerate}[leftmargin=1.6em]
  \item Pair baseline and optimized observations by the recorded logical request, using the
  published ordering and family assignment.
  \item Sum costs within each family to obtain $(b_f,o_f)$.
  \item Compute $1-\sum_f o_f / \sum_f b_f$.
  \item For each of 10{,}000 replicates, draw $F$ family indices with replacement using the
  published mulberry32 generator and seed \texttt{0xa11}; sum the sampled paired costs and
  recompute the ratio.
  \item Sort the replicate ratios. Select the zero-based order statistic at index
  $\lfloor (B-1)p\rfloor$ for $p=0.025$ and $0.975$, with no interpolation, matching the
  published implementation.
  \item As a separate secondary analysis, average the per-family ratios and bootstrap that mean
  using the same sampled indices.
\end{enumerate}
All observed and resampled primary denominators in these artifacts are positive. A general
implementation must report undefined ratios instead of silently replacing them by zero. The
companion script checks input hashes and reproduces the published pooled points and endpoints.
It is a computational audit of stored observations, not a new sample of model behavior.

\section*{Appendix B. Publication evidence still required}
The primary estimator correction can be made without changing the historical headline
percentages. Claims of general losslessness, independently identified mechanism effects and
quality non-inferiority cannot be restored by editorial changes alone. They require
implementation changes or additional experiments. Specifically, the quality pilot needs saved
outputs and validated grading; generalized prefix rewriting needs a sound applicability contract;
causal factorial claims need independent replicated, controlled assignments; and the gateway
interval needs sufficient session-level data. Each released table should identify its exact
artifact, model, run date, SDK version, catalog and scope.

\section*{Appendix C. Resumen en español}
Esta revisión conserva los resultados que se han podido recalcular y corrige su interpretación.
El ahorro agregado es el cociente entre sumas de costes: 31{,}50\,\% en OpenAI y 75{,}08\,\% en
Anthropic. La media no ponderada entre familias da 22{,}88\,\% y 70{,}71\,\%,
respectivamente, y constituye otra métrica. Se amplía la fórmula de coste para separar entrada
normal, lecturas y escrituras de caché por duración y salida facturable. Los cuatro libros
describen actividad; no demuestran una partición causal del ahorro.

Los ensayos de noviembre se presentan como exploratorios. Se corrigen las tasas reales de
repetición y la interpretación de las interacciones. El ensayo de cascada no demuestra no
inferioridad: el evaluador admite coincidencias parciales y no publica respuestas individuales.
La reordenación por líneas puede romper estructuras JSON. El borrador propone contratos
explícitos y pruebas adicionales antes de sostener garantías generales. No se han ejecutado
nuevas llamadas a proveedores ni conciliado facturas.

\end{document}